\documentclass[runningheads]{llncs}

\usepackage{accv}

\usepackage{accvabbrv}

\usepackage{graphicx}
\usepackage{booktabs}
\usepackage{array}
\usepackage{xcolor}
\usepackage{amsmath}
\usepackage{amssymb}

\usepackage[accsupp]{axessibility}  

\usepackage{hyperref}

\usepackage{orcidlink}

\begin{document}

\title{MotionID: Motion-Aware Identity Anchoring for Identity-Preserving Video Generation}

\titlerunning{MotionID: Motion-Aware Identity Anchoring}

\author{Yiming Zhong\inst{1} \and
Haoming Shen\inst{1} \and
Jianjie Luo\inst{1}\thanks{Corresponding author: jianjieluo@gdut.edu.cn.} \and
Jiajie Lin\inst{2} \and \\
Yi Yu\inst{2} \and
Zhenguo Yang\inst{1}}

\authorrunning{Y.~Zhong et al.}

\institute{
Guangdong University of Technology, China
\and
Hiroshima University, Japan
}

\maketitle

\begin{abstract}
Identity-preserving video generation (IPVG) requires synthesizing prompt-aligned videos while maintaining a recognizable reference identity across complex temporal variations. Existing methods usually inject identity as a global condition during generation, leaving the temporal allocation of identity evidence implicit and making identity preservation unstable under heterogeneous motion. However, determining where such evidence should be placed remains non-trivial, since visually similar motion magnitudes can correspond to different identity preservation demands. To address this, we propose \textbf{MotionID}, a training-free framework that treats identity preservation as adaptive temporal allocation of identity constraints over a prompt-generated motion trajectory. It decouples identity anchoring from video synthesis, allowing identity constraints to be planned explicitly after a motion-consistent source trajectory is obtained. MotionID allocates identity anchors by modeling the relation between motion structure and identity preservation demand, enabling adaptive identity constraint placement along the video timeline. Governed by motion structure rather than motion magnitude,
this design strengthens identity evidence in identity-sensitive temporal regions while reducing unnecessary intervention in motion-stable intervals, improving the balance between identity fidelity and motion naturalness. MotionID outperforms prior approaches on the OpenS2V-Eval Human-Domain benchmark and achieves the best TotalScore, validating the effectiveness of motion-aware identity anchoring.
\end{abstract}

\section{Introduction}
\label{sec:intro}

\begin{figure*}[tb]
    \centering
    \includegraphics[width=0.98\textwidth]{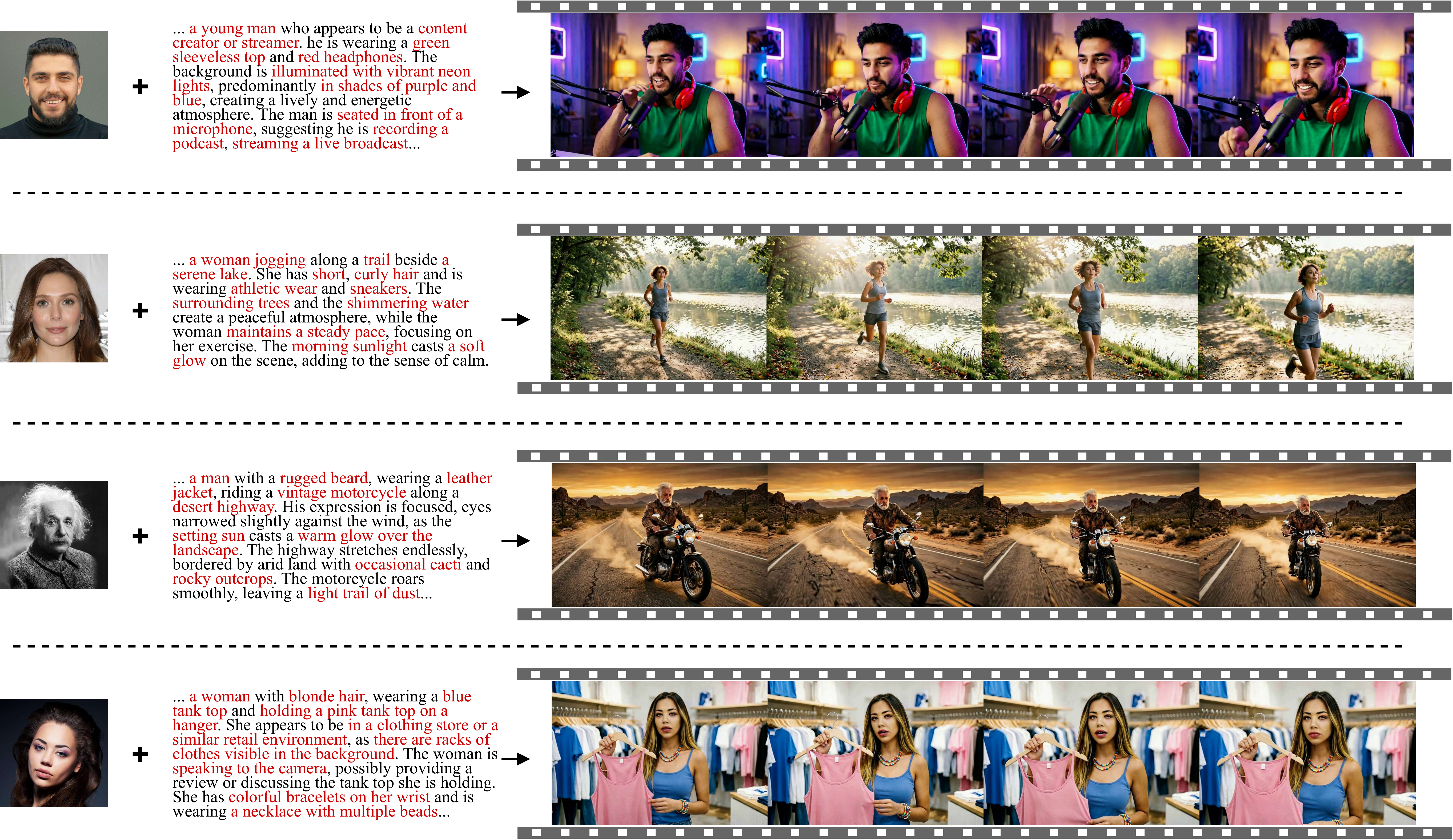}
    \caption{Identity-preserving video generation (IPVG) examples of our method. Given a reference image and a text prompt, our method can generate high-quality human-centered videos while preserving identity.}
    \label{fig:teaser}
\end{figure*}

Identity-preserving video generation (IPVG) aims to synthesize a temporally coherent video conditioned on a text prompt and a reference identity while keeping the generated subject recognizable throughout the sequence, as illustrated in Figure~\ref{fig:teaser}. Unlike identity-preserving image generation, IPVG requires identity fidelity to be maintained under continuous temporal changes, including pose variation, expression dynamics, lighting changes, motion blur, and partial occlusion~\cite{yuan2025identity,zhang2025fantasyid,wei2024dreamvideo,chen2504skyreels,guo2026dreamid2, luo2026keyid}. Therefore, identity preservation in video is not merely a frame-level appearance matching problem. It also depends on how reliably identity evidence is maintained and propagated along the timeline.

Recent IPVG methods mainly differ in how they inject the reference identity into the generation process. Training-based methods fine-tune adapters or identity branches on ID-matched data~\cite{li2025personalvideo,zhang2025magicmirror,zhong2025concat,xue2026stand,wang2026refalign}, allowing the generator to access identity information throughout denoising. Training-free methods avoid additional training by enhancing the input prompt, reference image, or sampling process of a frozen generator~\cite{gao2025identity,wang2025identity}. Despite their differences, both paradigms still leave the temporal use of identity evidence largely implicit inside the generator~\cite{li2025personalvideo,zhang2025magicmirror,gao2025identity,wang2025identity}. The model must simultaneously determine scene layout, motion evolution, prompt alignment, and identity preservation within a coupled generation process. As a result, identity constraints may be insufficient in identity-sensitive intervals, leading to identity drift, or overly imposed in easier intervals, causing unnatural local artifacts and reduced motion smoothness.

This limitation motivates us to revisit IPVG from a temporal constraint perspective. Once a source video with a coherent motion trajectory is available, identity preservation does not necessarily require dense identity enforcement on every frame. Instead, it can be reformulated as selecting a limited number of temporal states as identity anchors, refining their identity, and using them to guide video reconstruction. Under this formulation, the central problem becomes temporal identity allocation, determining where identity constraints should be placed along the timeline under a fixed identity-anchor budget. A uniform schedule ignores the temporal heterogeneity of video dynamics, while a motion-magnitude-based schedule assumes that faster motion always requires more anchors. However, this assumption does not fully reflect the role of motion structure in identity preservation.

Our key observation is that anchor demand depends more on local motion relations than on motion magnitude alone. Specifically, in high-motion but regular intervals, the motion trajectory often provides strong temporal guidance, and sparse identity anchors can be sufficient for reconstruction. In contrast, static or low-amplitude intervals may contain subtle but identity-sensitive changes. Crucially, these changes are not always captured by motion magnitude, yet they can easily weaken or distort facial identity if identity evidence is too sparse. Therefore, effective identity anchoring should allocate anchors according to the relation between motion structure and identity sensitivity, rather than following a single global density or a purely magnitude-driven rule. Moreover, mixed-motion videos further require segment-level allocation, precisely because different temporal segments may demand different anchor densities.

To this end, we propose \textbf{MotionID}, a training-free framework for identity-preserving video generation. Given a text prompt and a reference identity, our method first obtains a prompt-generated source video from a video generator, using it as a coherent motion and layout trajectory. It then profiles global and segment-level motion relations and allocates a limited identity-anchor budget accordingly. Specifically, sparse anchors are assigned to temporally regular intervals where motion priors are sufficient, while denser anchors are assigned to intervals where additional identity evidence is more beneficial. Around each planned anchor, an identity-aware and quality-aware local selection strategy then chooses a reliable source frame for identity refinement. Finally, source-aligned target assignment preserves the temporal meaning of the selected anchors during reconstruction, thereby producing an output video that improves identity fidelity while maintaining motion continuity.

We evaluate MotionID on the OpenS2V-Eval Human-Domain benchmark~\cite{yuan2026opens2v} against both closed-source and open-source subject-to-video generation systems. Module ablation isolates the contributions of identity-aware candidate search, reliability-aware anchor selection, and budgeted anchor allocation. We report the OpenS2V-Eval metric suite, with TotalScore aggregating Aesthetics, FaceSim, GmeScore, MotionSmoothness, MotionAmplitude, and NaturalScore for a balanced evaluation of identity fidelity, visual quality, and temporal coherence.

Our contributions are summarized as follows:
\begin{itemize}
\item We reformulate identity-preserving video generation as a budgeted temporal identity allocation problem, and identify that anchor demand is governed by local motion relations rather than motion magnitude alone.
\item We propose a training-free motion-aware identity anchoring framework that decouples video dynamics synthesis from identity integration through segment-level anchor planning and reliability-aware local selection.
\item We validate the proposed method on the OpenS2V-Eval Human-Domain benchmark, achieving state-of-the-art TotalScore.
\end{itemize}

\section{Related Work}
\label{sec:related}

\noindent\textbf{Video Generation Foundation Models.}
Video generation has progressed from image diffusion~\cite{ho2020denoising,rombach2022high} through latent diffusion to video diffusion transformers~\cite{peebles2023scalable} and rectified-flow backbones~\cite{esser2024scaling}.
Early T2V models~\cite{chen2023videocrafter1,wang2023modelscope,blattmann2023stable} established basic temporal coherence, while recent large-scale DiT and flow-based models~\cite{yang2025cogvideox,kong2024hunyuanvideo,wan2025wan,jiang2025vace,hacohen2026ltx} substantially improve generation quality, prompt following, and multi-condition controllability.
Human-centric generation further incorporates multimodal conditioning into these backbones~\cite{chen2025humo}.
Generative modeling and visual-language learning are also mutually beneficial~\cite{luo2021coco,pan2022auto,luo2024unleashing}.
These models deliver high generation quality and strong reference-conditioned controllability. They are not specifically designed for identity-preserving video generation, yet they provide powerful foundation models on which IPVG methods can build.

\noindent\textbf{Identity-Preserving Video Generation.}
IPVG aims to synthesize prompt-aligned videos while maintaining a recognizable reference identity under temporal variation.
Existing methods divide into two paradigms based on whether they modify model parameters for identity injection.

Training-based IPVG augments foundation models with identity-specific modules learned from ID-matched data.
Early work customizes model weights per subject~\cite{wei2024dreamvideo,chefer2024still,li2025personalvideo}. Later approaches design dedicated architectures that fuse identity features with video representations through face encoders, reference branches, latent conditioning, or representation alignment~\cite{he2024id,yuan2025identity,zhang2025fantasyid,zhang2025magicmirror,zhong2025concat,xue2026stand,wang2026refalign,wang2026anyid,lireactid,xu2025improving,guo2026dreamid2}.
These methods improve identity fidelity but entangle layout generation, motion synthesis, and identity preservation in a single denoising process.
Fine-tuning on scarce ID-matched data further degrades prompt adherence under complex motion, causing copy-paste artifacts and temporal identity drift.
Training-free methods keep the generator frozen and steer identity preservation through input-side enhancement.
TPIGE~\cite{gao2025identity} applies face-aware prompt rewriting and spatiotemporal guidance. Wang et al.~\cite{wang2025identity} decompose generation into cascaded T2I and I2V stages.
These approaches avoid training overhead, yet operate solely at the conditioning stage. Once generation begins, identity receives no further correction, making long-sequence consistency hard to guarantee.

Both training-based and training-free paradigms treat identity as a global condition whose temporal allocation is left implicit. The generator is never informed when identity evidence should be strengthened or relaxed. Rather than injecting identity throughout generation, MotionID reformulates IPVG as budgeted temporal identity allocation over a pre-obtained motion trajectory. By decoupling dynamics synthesis from identity integration, MotionID explicitly determines where identity evidence is most needed along the timeline.

\section{Method}
\label{sec:method}

\begin{figure*}[tb]
    \centering
    \includegraphics[width=\textwidth]{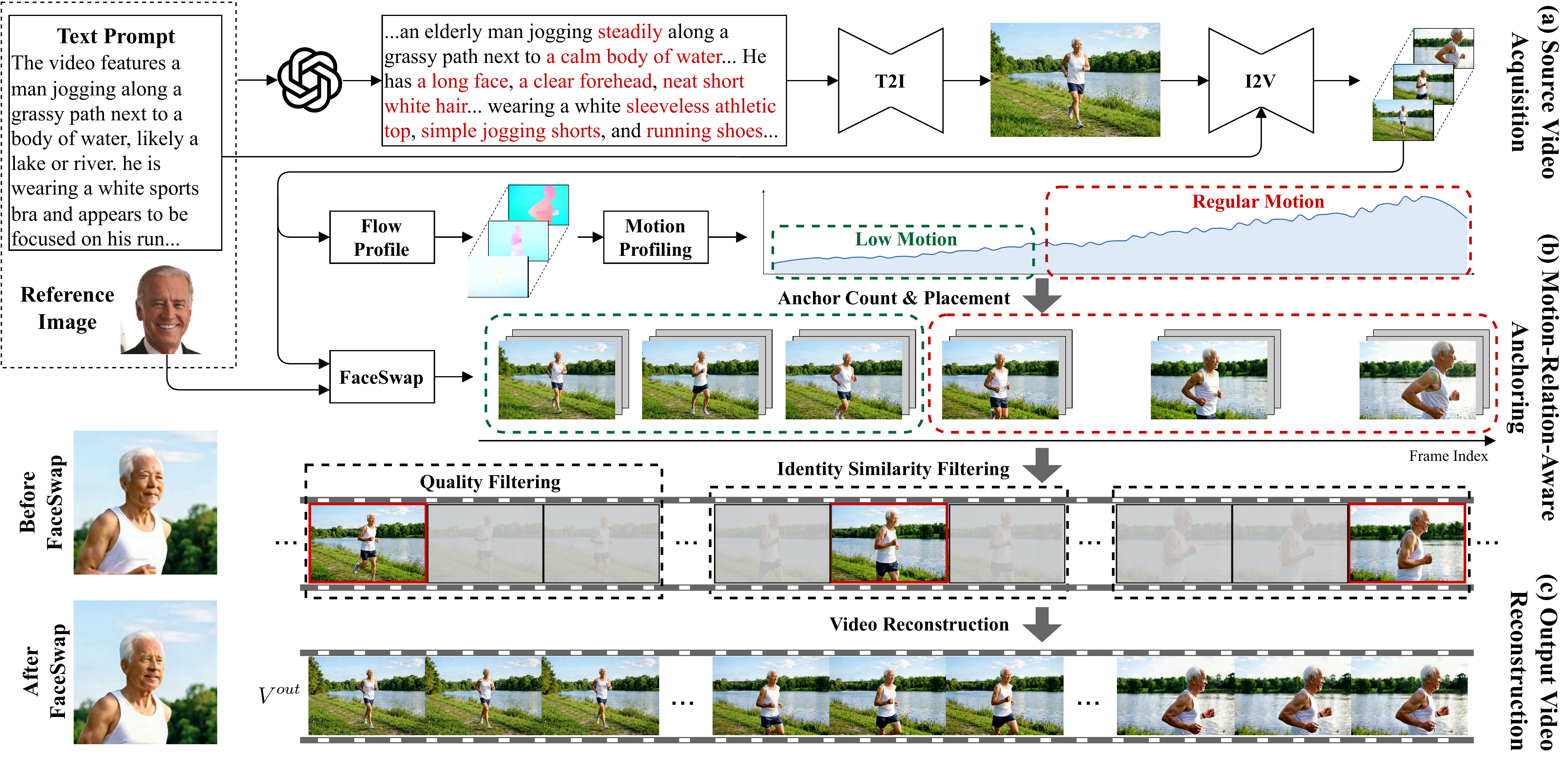}
    \caption{Overview of MotionID. (a) Source Video Acquisition. A vision-language model extracts non-identity attributes from the reference image and merges them into an enhanced prompt, from which a text-to-image model generates the first frame and an image-to-video model synthesizes the full source video as an identity-agnostic motion trajectory. (b) Motion-Aware Identity Anchoring. Optical flow profiles the source motion, and the anchor budget is allocated by local motion relations, denser in static intervals and sparser in temporally regular high-motion intervals. Around each planned anchor, identity-refined candidates are searched within a local window and the most reliable is selected. (c) Output Video Reconstruction. Selected anchors are mapped to the target timeline and motion-compensated interpolation reconstructs the output video with preserved identity and temporal coherence.}
    \label{fig:framework}
\end{figure*}

\subsection{Overview}

Given a reference identity image $I^{\mathrm{ref}}$ and an input text prompt $P$, our goal is to generate an output video $V^{\mathrm{out}}$ of $M$ frames that follows the prompt-described motion and scene while preserving the target identity. To this end, we first construct an identity-agnostic source video $V^{s} = \{I_1^s, I_2^s, \dots, I_N^s\}$ of $N$ frames that provides the scene layout and motion trajectory, and then select a sparse set of identity anchors from $V^s$ to guide the reconstruction of $V^{\mathrm{out}}$.

The core design principle of our framework is to decouple video dynamics synthesis from identity integration. Specifically, our framework comprises three stages: (1) Source Video Acquisition (SVA), (2) Motion-Aware Identity Anchoring (MAIA), and (3) Output Video Reconstruction (OVR). As illustrated in Figure~\ref{fig:framework}, SVA first generates an identity-agnostic source video $V^s$ that provides the necessary scene layout and motion trajectory. This strategy allows the video generation foundation model to allocate full capacity toward prompt adherence and temporal coherence. Subsequently, MAIA allocates sparse identity constraints along the full timeline according to local motion relations and selects reliable refined frames around each planned anchor position, where motion relations determine the temporal anchor budget and identity and reliability cues determine the final anchor frames. Finally, OVR maps the selected anchors to the corresponding target timeline and reconstructs the full output video through motion-compensated interpolation, handling identity fidelity explicitly through sparse but reliable temporal constraints. 

\subsection{Source Video Acquisition}
\label{sec:source_video_acquisition}

The purpose of source video acquisition is to obtain a temporally coherent motion carrier before explicit identity correction. 
Directly enforcing the reference identity during this stage may entangle identity with pose, illumination, and background, which can reduce motion flexibility and introduce copy-paste artifacts. 
Therefore, we use the reference image only to provide non-identity visual cues that are useful for constructing a plausible initial subject and scene.

Given the input prompt $P$ and the reference identity image $I^{\mathrm{ref}}$, we first employ a vision-language model to extract a concise subject description, including attributes such as hairstyle, clothing, body shape, and other visible non-facial details. 
The extracted description is merged with the original prompt to obtain an enhanced prompt:
\begin{equation}
    \bar{P} = \mathrm{VLM}(P, I^{\mathrm{ref}}).
\end{equation}
The enhanced prompt $\bar{P}$ provides richer visual specificity for image generation, while avoiding direct facial identity enforcement.

We then generate the first frame of the source video using a text-to-image model (T2I):
\begin{equation}
    I_1^s = \mathrm{T2I}(\bar{P}).
\end{equation}
The first frame establishes the spatial and visual foundation of the source video. Because T2I models are trained on substantially higher-quality image data than video generation models, offloading spatial layout and subject appearance to this step allows the subsequent I2V stage to focus primarily on motion synthesis and temporal coherence.

Starting from $I_1^s$, we synthesize the complete source video using an image-to-video model (I2V):
\begin{equation}
    V^s = \{I_1^s, I_2^s, \dots, I_N^s\} = \mathrm{I2V}(I_1^s, P).
\end{equation}
Here, we use the original prompt $P$ rather than $\bar{P}$ to preserve the intended action and scene semantics during video generation. The resulting source video is treated as a motion and layout prior. Its facial identity is not assumed to be correct, and identity preservation is instead deferred to the subsequent anchor selection and reconstruction stages.

\subsection{Motion-Aware Identity Anchoring}
\label{sec:maia}

Given the source video $V^s$, the central problem becomes how to place a limited number of identity constraints along the timeline. Editing every frame is unnecessary and may introduce temporal flickering, while using too few anchors can cause identity drift during reconstruction. We therefore formulate identity preservation as a budgeted temporal anchor allocation problem: a small number of source frames are selected, refined with the reference identity, and then used as sparse constraints for full-video reconstruction.

A reliable identity anchor must satisfy two requirements. First, it should be placed at a temporally meaningful position where identity evidence is useful for reconstruction. Second, the selected frame itself must be suitable for identity refinement, since motion blur can degrade face swapping. To satisfy both requirements, we decouple anchor selection into two levels: motion statistics determine the nominal anchor positions, while identity and quality criteria determine the final source frames within local temporal windows.

\subsubsection{Budgeted Anchor Allocation.}
\label{sec:budgeted_anchor_allocation}

Identity anchors serve as sparse temporal constraints for preserving the target identity during reconstruction. Since videos exhibit different motion patterns over time, a fixed global anchor density is insufficient to capture the varying identity demand along the timeline. In low-motion intervals, viewers have more time to inspect facial details, making identity errors more perceptible. In high-amplitude but temporally regular motion, the motion trajectory often provides strong temporal guidance, allowing intermediate states to be inferred from sparse anchors. Therefore, we allocate the anchor budget according to local motion relations rather than motion magnitude alone.

To characterize the motion structure of the source video, we estimate the frame-to-frame motion sequence:
\begin{equation}
    D = \mathrm{FlowProfile}(V^s),
\end{equation}
where $D=\{d_i\}_{i=1}^{N-1}$ denotes the temporal displacement profile estimated from average optical-flow magnitudes between adjacent source frames.

The resulting motion sequence is summarized by global and segment-level statistics. We use these statistics for coarse motion profiling, where thresholded global motion identifies low-motion clips and strong motion contrast indicates mixed-motion segments. The anchor budget $K$ specifies both the anchor count and per-segment placement according to the assigned motion states, with denser anchors for low-motion intervals and sparser anchors for temporally regular motion intervals. Within each segment, or the full video for single-state clips, nominal anchors are placed uniformly at regular intervals, yielding a set of anchor frame indices along the frame axis: 
\begin{equation}
    A = \{a_k\}_{k=1}^{K}.
\end{equation}

This stage only determines where identity constraints should be placed in the timeline. The actual anchor frames are not fixed yet. This separation is important because motion statistics are useful for temporal allocation, but they cannot guarantee that a specific frame is suitable for identity refinement.

\subsubsection{Identity-Aware Candidate Search.}
\label{sec:identity_aware_candidate_search}

After obtaining the nominal anchor positions, we search for identity-consistent candidates around each position. For each nominal anchor $a_k$, we define a local temporal window:
\begin{equation}
    W_k = [a_k-r,\,a_k+r]\cap[1,N],
\end{equation}
where $r$ is the search radius. The local window allows the method to avoid degraded frames while preserving the temporal semantics of the nominal anchor.

For every frame $j\in W_k$, we apply explicit identity refinement using a FaceSwap model:
\begin{equation}
    \bar{I}_j = \mathrm{FaceSwap}(I_j^s, I^{\mathrm{ref}}).
\end{equation}
We then compute the identity similarity between the refined frame $\bar{I}_j$ and the reference image $I^{\mathrm{ref}}$ using FaceSim:
\begin{equation}
    u_j = \mathrm{FaceSim}(\bar{I}_j, I^{\mathrm{ref}}).
\end{equation}
Frames whose identity similarity exceeds a threshold $\tau$ are retained as identity-valid candidates through identity similarity filtering:
\begin{equation}
    C_k = \{j \mid j\in W_k,\ u_j \geq \tau\}.
\end{equation}

This local search has two advantages. First, it prevents the anchor from drifting too far away from its planned temporal position. Second, it provides multiple identity-refined candidates, allowing the following reliability stage to choose the most stable anchor rather than relying only on identity similarity.

\subsubsection{Reliability-Aware Anchor Selection.}
\label{sec:reliability_aware_anchor_selection}

High identity similarity does not necessarily imply that a frame is a reliable anchor. Face-swapping may produce locally corrupted facial structures, unnatural boundaries near occlusions, or blurry facial details, especially under fast motion or large pose variation. Such frames can harm reconstruction even if their identity score is high. Therefore, we apply quality filtering by further evaluating each candidate using a reliability score.

For each identity-valid candidate $j\in C_k$, we compute:
\begin{equation}
    q_j = \mathrm{Quality}(\bar{I}_j, I^{\mathrm{ref}}),
\end{equation}
where $\mathrm{Quality}(\cdot)$ evaluates face sharpness, facial-structure coherence, and occlusion-boundary naturalness, controlled by a sharpness threshold $\tau_s$ and VLM quality thresholds $\tau_q$ and $\tau_q^{\mathrm{occ}}$ for regular and valid-occlusion cases, respectively. Structurally corrupted faces, such as faces with distorted landmarks, fused facial regions, or broken face boundaries, are rejected because they provide misleading supervision for reconstruction. Naturally occluded faces, however, are evaluated under a relaxed criterion. For example, a hand partially covering the face may correspond to a legitimate temporal state, and discarding such frames would remove valid identity evidence that the reconstruction stage can exploit.

The final anchor for the $k$-th nominal position is selected as:
\begin{equation}
    j_k = \arg\max_{j\in C_k} q_j.
\end{equation}
If no valid candidate is found in the local window, the corresponding nominal anchor is skipped. The final identity-anchor set is:
\begin{equation}
    \bar{A} = \{j_k\}_{k=1}^{K'},
\end{equation}
where $K'\leq K$ is the number of successfully selected anchors.

By combining motion-aware planning with local reliability-aware selection, our method ensures that anchors are not only temporally informative but also suitable for identity refinement.

\subsection{Output Video Reconstruction}
\label{sec:output_video_reconstruction}

The selected anchors provide sparse identity-corrected temporal states. To obtain the complete output video, we map these anchors from the source timeline to the target timeline and reconstruct the intermediate frames.

Since the source video contains $N$ frames and the output video contains $M$ frames, each selected source index $j_k$ is mapped to a target-frame position by affine temporal rescaling:
\begin{equation}
    t_k = 1 + \left\lfloor
    \frac{M-1}{N-1}(j_k-1)
    \right\rceil.
\end{equation}
This source-aligned mapping preserves the temporal meaning of each selected anchor, ensuring that an anchor chosen from a specific motion state constrains the corresponding state in the output video.

Given the mapped identity anchors $\{(t_k,\bar{I}_{j_k})\}_{k=1}^{K'}$, we reconstruct the full output video using LTX-2~\cite{hacohen2026ltx} as the reconstruction backbone:
\begin{equation}
    V^{\mathrm{out}} = \mathrm{LTX\text{-}2}(\{(t_k,\bar{I}_{j_k})\}_{k=1}^{K'}).
\end{equation}
The edited anchors are placed at their mapped temporal positions as keyframe conditions, and LTX-2 synthesizes the intermediate frames using its learned video prior. As a result, the output video preserves the prompt-aligned motion trajectory of the source video while consistently propagating the refined identity across the entire reconstructed sequence.

Overall, our framework converts identity preservation from implicit global conditioning into an explicit temporal constraint allocation. 
By placing identity anchors according to motion relations and selecting reliable refined frames within corresponding local windows, the method thereby improves its identity fidelity without sacrificing motion continuity.

\section{Experiments}
\label{sec:experiments}

\subsection{Implementation Details}
\label{sec:implementation_details}

The subject recognition and prompt enhancement modules are implemented using GPT-5.4~\cite{singh2025openai}. The initial frame is generated by ERNIE-Image-Turbo~\cite{liu2026ernie}.
For the generation of the source video, Wan2.2~\cite{wan2025wan} is adopted as the image-to-video diffusion backbone.
During the stage of explicit identity refinement, inswapper\_128\footnote{\url{https://github.com/deepinsight/insightface}} is applied, and ArcFace~\cite{deng2019arcface} is used for candidate identity filtering.
Additionally, we instantiate the reconstruction model with LTX-2.3~\cite{hacohen2026ltx} and use its official keyframe interpolation pipeline.
For the Motion-Aware Identity Anchoring, we use RAFT-large~\cite{teed2020raft} to estimate optical flow at $768\times512$ resolution with a $96\times96$ pooled flow grid for motion profiling.
The motion-aware planner adaptively allocates 3 to 8 anchors according to the estimated motion state, with denser allocation for static or low-motion intervals and sparser allocation for temporally regular high-motion intervals.
Identity-aware local selection uses a source search radius of 6 frames and retains candidates whose ArcFace similarity exceeds 0.5, while reliability-aware selection expands the search radius to 12 frames.
For reliability-aware selection, we set $\tau_s=0.30$, $\tau_q=4$, and $\tau_q^{\mathrm{occ}}=3$ for valid occlusions.
Regarding the temporal configuration, the source video is generated to consist of $N=81$ frames with a duration of 5 seconds. The final output video comprises $M=121$ frames within the same duration.

\subsection{Dataset and Evaluation Metrics}
\label{sec:dataset_metrics}

\noindent\textbf{Datasets.}
We evaluate our method on the OpenS2V-Eval Human-Domain benchmark~\cite{yuan2026opens2v}, which is designed for subject-to-video generation with human identity references.
OpenS2V-Eval defines seven subject-to-video categories, with 30 test samples for each category.
Following the official Human-Domain protocol, we evaluate on the two human-related categories, namely single-face-to-video and single-body-to-video, resulting in 60 test samples in total.
This setting directly matches the goal of identity-preserving video generation, requiring simultaneous preservation of the reference identity, adherence to the text instruction, and natural temporal dynamics.

\noindent\textbf{Evaluation Metrics.}
We report the OpenS2V-Eval Human-Domain metric suite.
The overall performance is measured by TotalScore, which aggregates six normalized sub-metrics: Aesthetics, FaceSim, GmeScore, MotionSmoothness, MotionAmplitude, and NaturalScore.
FaceSim evaluates identity fidelity using CurFace~\cite{huang2020curricularface}.
GmeScore evaluates text-video relevance. MotionSmoothness and MotionAmplitude measure temporal smoothness and motion strength, respectively.
Aesthetics and NaturalScore evaluate visual quality and subject naturalness.
This metric suite provides a balanced evaluation of identity-preserving video generation, since a method that performs well on a single metric can still suffer from weak identity preservation, poor prompt alignment, unnatural subject appearance, or unstable motion.
ArcFace~\cite{deng2019arcface} is used only for our inference-time filtering, avoiding circular evaluation.

\subsection{Performance Comparison}
\label{sec:performance_comparison}

\subsubsection{Compared Methods.}
\label{sec:compared_methods}

Following recent OpenS2V-Eval comparisons~\cite{xue2026stand,wang2026refalign}, we compare our method with representative closed-source and open-source subject-to-video generation systems. Closed-source baselines include Hailuo\footnote{\url{https://hailuoai.video/}}, Kling~1.6\footnote{\url{https://klingai.com/}}, Vidu~2.0~\cite{bao2024vidu}, and Pika~2.1\footnote{\url{https://pika.art/}}. Open-source baselines include VACE~\cite{jiang2025vace}, Phantom~\cite{liu2025phantom}, Stand-In~\cite{xue2026stand}, HunyuanCustom~\cite{hu2025hunyuancustom}, Concat-ID~\cite{zhong2025concat}, MAGREF~\cite{deng2025magref}, SkyReels-A2~\cite{chen2504skyreels}, EchoVideo~\cite{wei2025echovideo}, FantasyID~\cite{zhang2025fantasyid}, VideoMaker~\cite{wu2024videomaker}, ConsisID~\cite{yuan2025identity}, and ID-Animator~\cite{he2024id} variants. These methods span both general subject-to-video generation and human identity-preserving video generation, providing a suitable basis for evaluating Human-Domain performance.

\subsubsection{Quantitative Evaluation.}
\label{sec:quantitative_evaluation}

\begin{table}[tb]
\centering
\caption{Comparison of subject-to-video generation models on the OpenS2V-Eval Human-Domain benchmark~\cite{yuan2026opens2v} across metrics: TotalScore, Aesthetics, NaturalScore, Face Similarity, GmeScore, Motion Smoothness, and Motion Amplitude. Models are listed by TotalScore. The best-performing result is highlighted in bold, and the second-best is underlined.}
\label{tab:opens2v_human_domain}
\resizebox{\textwidth}{!}{%
\begin{tabular}{lccccccc}
\toprule
\textbf{Method} & \textbf{Total.}$\uparrow$ & \textbf{Aes.}$\uparrow$ & \textbf{Natural.}$\uparrow$ & \textbf{FaceSim}$\uparrow$ & \textbf{Gme.}$\uparrow$ & \textbf{M. Smo.}$\uparrow$ & \textbf{M. Amp.}$\uparrow$ \\
\midrule
\multicolumn{8}{l}{\textit{Closed-source}} \\
\midrule
Pika 2.1 & 54.17 & 52.39 & 58.62 & 29.42 & \textbf{75.03} & 85.29 & 28.77 \\
Kling 1.6 & 56.39 & 50.94 & 58.91 & 41.02 & 67.79 & 84.75 & \underline{50.02} \\
Vidu 2.0~\cite{bao2024vidu} & 56.82 & 47.33 & 64.86 & 38.50 & 70.43 & 91.31 & 14.54 \\
Hailuo & 62.54 & 52.75 & 60.12 & 57.69 & 71.42 & \textbf{99.10} & 31.80 \\
\midrule
\multicolumn{8}{l}{\textit{Open-source}} \\
\midrule
ID-Animator~\cite{he2024id} & 43.63 & 42.03 & 35.69 & 31.56 & 52.91 & 94.69 & 33.54 \\
VideoMaker~\cite{wu2024videomaker} & 45.31 & 31.76 & 17.36 & \textbf{76.45} & 45.28 & 77.50 & \textbf{50.09} \\
Concat-ID-CogVideoX~\cite{zhong2025concat} & 51.47 & 44.13 & 44.03 & 43.87 & 73.67 & 81.90 & 31.07 \\
ConsisID~\cite{yuan2025identity} & 51.86 & 41.77 & 48.06 & 43.19 & 72.03 & 79.83 & 37.99 \\
FantasyID~\cite{zhang2025fantasyid} & 52.50 & 45.60 & 56.25 & 32.48 & 72.68 & 85.44 & 23.41 \\
VACE-P1.3B~\cite{jiang2025vace} & 53.09 & 51.91 & 62.92 & 19.98 & 73.27 & 95.80 & 8.78 \\
EchoVideo~\cite{wei2025echovideo} & 53.57 & 39.93 & 52.92 & 48.65 & 68.40 & 77.96 & 35.58 \\
VACE-1.3B~\cite{jiang2025vace} & 54.65 & \underline{53.18} & 64.44 & 22.29 & 73.61 & 95.84 & 16.87 \\
MAGREF-480P~\cite{deng2025magref} & 55.72 & 51.20 & 63.61 & 32.87 & 70.88 & 90.26 & 14.76 \\
Concat-ID-Wan~\cite{zhong2025concat} & 55.76 & 43.13 & 54.86 & 50.05 & 71.90 & 85.86 & 17.19 \\
SkyReels-A2-P14B~\cite{chen2504skyreels} & 57.30 & 39.89 & 62.22 & 55.01 & 63.63 & 80.19 & 31.49 \\
Phantom-1.3B~\cite{liu2025phantom} & 57.83 & 50.80 & 58.61 & 46.29 & 72.17 & 92.02 & 14.09 \\
HunyuanCustom~\cite{hu2025hunyuancustom} & 57.84 & 49.67 & 49.31 & 62.25 & 69.78 & 84.73 & 15.13 \\
Stand-In~\cite{xue2026stand} & 61.21 & 51.25 & \textbf{68.47} & 47.99 & 69.91 & 97.90 & 5.03 \\
Phantom-14B~\cite{liu2025phantom} & 61.76 & 49.14 & 61.67 & 55.04 & 72.55 & 94.81 & 41.24 \\
VACE-14B~\cite{jiang2025vace} & \underline{63.45} & 52.78 & 61.53 & 64.65 & 69.53 & 94.96 & 11.76 \\
\midrule
\textbf{MotionID (Ours)} & \textbf{69.36} & \textbf{61.17} & \underline{65.28} & \underline{71.98} & \underline{73.91} & \underline{98.20} & 28.11 \\
\bottomrule
\end{tabular}%
}
\end{table}

Table~\ref{tab:opens2v_human_domain} reports the comparison on the OpenS2V-Eval Human-Domain benchmark. Our method achieves the best TotalScore of 69.36, outperforming the strongest open-source baseline VACE-14B by 5.91 points and the strongest closed-source baseline Hailuo by 6.82 points. Besides, our method also achieves the best Aesthetics (61.17), the second-best FaceSim (71.98), the second-best NaturalScore (65.28), the second-best GmeScore (73.91), and the second-best MotionSmoothness (98.20). These gains span visual quality, identity fidelity, prompt alignment, and temporal smoothness, confirming that the improvement in TotalScore comes from a balanced advance across complementary dimensions rather than from over-optimizing any single metric.

The comparison with identity-oriented baselines further supports this observation. VideoMaker achieves the highest FaceSim score (76.45) but sacrifices both GmeScore and NaturalScore, yielding a TotalScore of only 45.31. Maximizing identity similarity alone can therefore compromise prompt alignment and subject naturalness. In contrast, our method maintains competitive identity fidelity while avoiding such trade-offs, thereby preserving strong text-video alignment, subject naturalness and temporal smoothness.

Although our method does not achieve the highest MotionAmplitude, this metric mainly measures the magnitude of video dynamics rather than motion correctness or identity consistency. Since large camera or subject motion is not always desirable without explicit prompt instructions, MotionID prioritizes identity-preserving and temporally smooth motion generation. The leading TotalScore therefore reflects a stronger overall balance across the Human-Domain evaluation suite rather than over-optimization of motion magnitude alone.

\begin{figure*}[tb]
    \centering
    \includegraphics[width=0.98\textwidth]{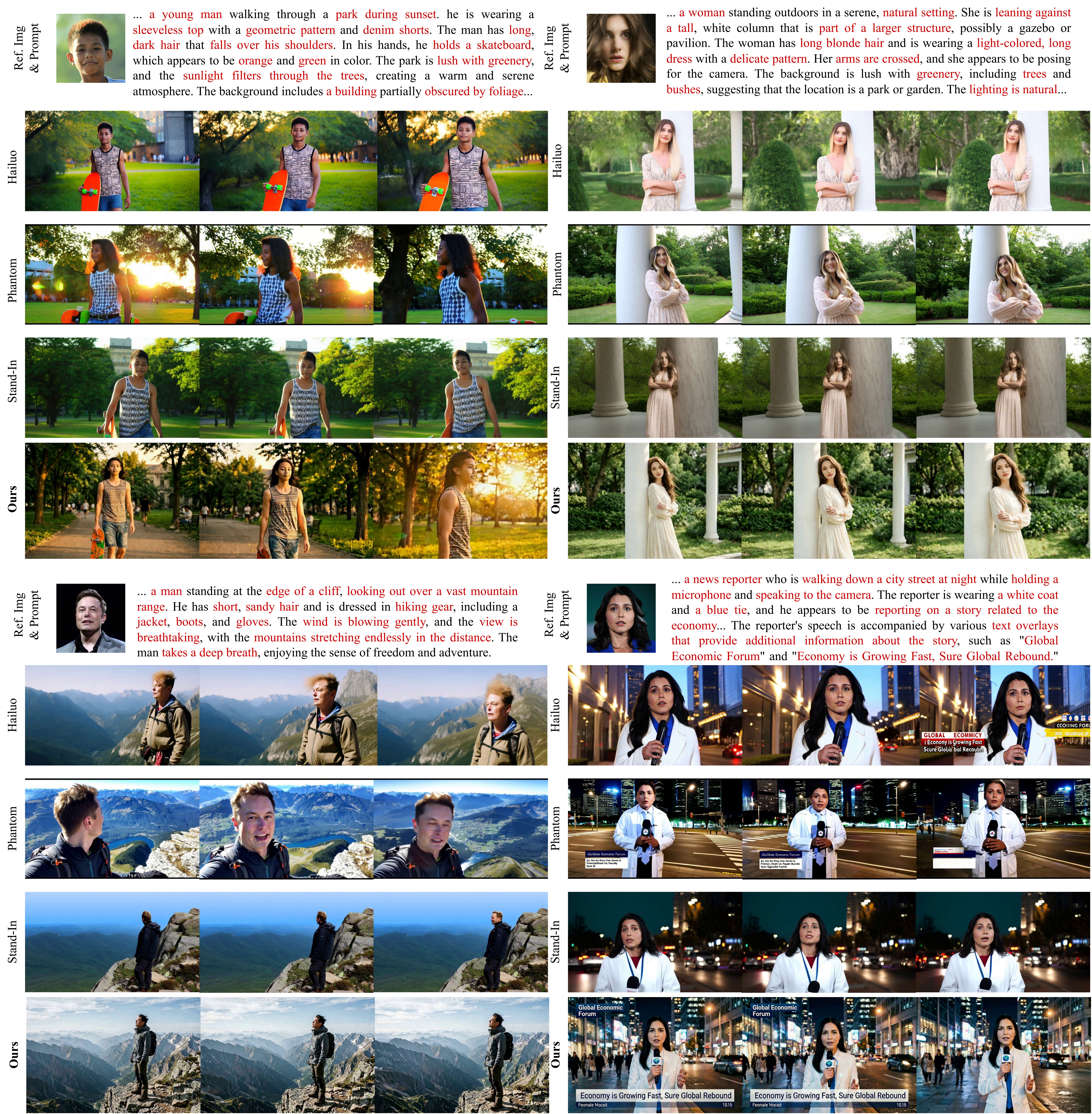}
    \caption{Qualitative comparison. Three evenly sampled frames are shown for each video. Our method achieves better preservation of identity consistency and video quality.}
    \label{fig:qualitative}
\end{figure*}

\subsubsection{Qualitative Evaluation.}
\label{sec:qualitative_evaluation}

Figure~\ref{fig:qualitative} presents a set of qualitative comparisons on four representative human-domain cases, covering walking motion, low-motion portrait scenes, large-viewpoint outdoor scenes, and nighttime reporting scenarios. We compare our method with the closed-source method Hailuo, as well as the open-source methods Phantom~\cite{liu2025phantom} and Stand-In~\cite{xue2026stand}.

Across these cases, existing methods show different limitations under different motion relations. In regular walking or large-viewpoint scenes, several baselines preserve the overall motion and background but suffer from identity drift or weak facial consistency. In low-motion scenes, where facial details are easier to inspect, baselines often produce noticeable identity mismatch, scale inconsistency, or over-smoothed facial details. In more complex scenes with foreground objects, nighttime lighting, or text overlays, unreliable identity injection can further introduce facial artifacts or unstable appearance.

Our method maintains more consistent identity throughout the generated video while preserving the prompt-specified scene structure and motion trajectory. It produces stable facial appearance in identity-sensitive intervals, avoids visible identity degradation under viewpoint or scale changes, and retains natural motion in dynamic scenes. The qualitative results support our formulation of identity preservation as a budgeted temporal allocation problem, where both temporal placement and anchor reliability are critical for balancing identity fidelity, prompt alignment, and motion naturalness.

\subsection{Experimental Analysis}
\label{sec:experimental_analysis}

\subsubsection{Ablation Study.}
\label{sec:ablation}

We conduct module ablation on the OpenS2V-Eval Human-Domain benchmark to evaluate each component's contribution within Motion-Aware Identity Anchoring (MAIA). We incrementally add Identity-Aware Candidate Search (IACS), Reliability-Aware Anchor Selection (RAAS), and Budgeted Anchor Allocation (BAA) to isolate their individual roles.

\begin{table}[tb]
\centering
\caption{Module ablation on the OpenS2V-Eval Human-Domain benchmark. IACS, RAAS, and BAA denote Identity-Aware Candidate Search, Reliability-Aware Anchor Selection, and Budgeted Anchor Allocation, respectively. FaceSim denotes the benchmark FaceSim score.}
\label{tab:module_ablation}
\resizebox{\textwidth}{!}{%
\begin{tabular}{cccccccccc}
\toprule
\textbf{IACS} & \textbf{RAAS} & \textbf{BAA} & \textbf{Total.}$\uparrow$ & \textbf{Aes.}$\uparrow$ & \textbf{FaceSim}$\uparrow$ & \textbf{Gme.}$\uparrow$ & \textbf{M. Smo.}$\uparrow$ & \textbf{M. Amp.}$\uparrow$ & \textbf{Natural.}$\uparrow$ \\
\midrule
$\checkmark$ &              &              & 68.75          & \textbf{61.31} & 70.97          & 73.90          & 98.10          & \textbf{28.18} & 64.03 \\
$\checkmark$ & $\checkmark$ &              & 68.57          & 61.29          & 70.00          & 73.89          & \textbf{98.21} & 27.47          & 64.31 \\
$\checkmark$ & $\checkmark$ & $\checkmark$ & \textbf{69.36} & 61.17          & \textbf{71.98} & \textbf{73.91} & 98.20          & 28.11          & \textbf{65.28} \\
\bottomrule
\end{tabular}%
}
\end{table}

Adding BAA to IACS + RAAS improves TotalScore from 68.57 to 69.36, driven primarily by identity and naturalness metrics, with FaceSim increasing from 70.00 to 71.98 and NaturalScore from 64.31 to 65.28.
Local candidate search and reliability selection alone are insufficient, since stronger candidates identified by IACS + RAAS become effective video-level identity constraints only when assigned to temporally appropriate states via budgeted anchor allocation.
The full IACS + RAAS + BAA combination thus improves the global balance among identity fidelity, naturalness, and temporal quality, rather than optimizing any single metric in isolation.

\subsubsection{Impact of Generation and Identity Strategies.}
\label{sec:generation_identity}

To assess whether the observed gains arise from the proposed temporal identity allocation design or from the choice of the underlying generation and identity strategies, we compare the full pipeline (SVA + MAIA + OVR) with two alternative configurations, where one replaces MAIA and OVR with DreamID-V~\cite{guo2026dreamid}, and the other replaces SVA with a direct text-to-video (T2V) backbone.

\begin{table}[tb]
\centering
\caption{Impact of generation and identity strategies on the OpenS2V-Eval Human-Domain benchmark. Full pipeline uses our SVA, MAIA, and OVR in all three stages. DreamID-V~\cite{guo2026dreamid} replaces MAIA and OVR with an integrated identity-preserving generation pipeline, while T2V replaces SVA with a direct generation approach.}
\label{tab:backbone_ablation}
\resizebox{\textwidth}{!}{%
\begin{tabular}{lccccccc}
\toprule
\textbf{Variant} & \textbf{Total.}$\uparrow$ & \textbf{Aes.}$\uparrow$ & \textbf{FaceSim}$\uparrow$ & \textbf{Gme.}$\uparrow$ & \textbf{M. Smo.}$\uparrow$ & \textbf{M. Amp.}$\uparrow$ & \textbf{Natural.}$\uparrow$ \\
\midrule
Full pipeline & \textbf{69.36} & 61.17 & \textbf{71.98} & \textbf{73.91} & 98.20 & 28.11 & \textbf{65.28} \\
MAIA + OVR $\rightarrow$ DreamID-V~\cite{guo2026dreamid} & 65.40 & \textbf{65.10} & 55.51 & 72.75 & \textbf{99.67} & \textbf{36.25} & 62.78 \\
SVA $\rightarrow$ T2V & 62.41 & 50.00 & 62.40 & 73.52 & 91.19 & 25.99 & 59.32 \\
\bottomrule
\end{tabular}%
}
\end{table}

Replacing MAIA and OVR with DreamID-V~\cite{guo2026dreamid} reduces TotalScore from 69.36 to 65.40, despite achieving the highest Aesthetics (65.10), MotionSmoothness (99.67), and MotionAmplitude (36.25) across the compared configurations. FaceSim drops sharply from 71.98 to 55.51, confirming that the full pipeline's advantage does not stem from visual quality, and that identity preservation instead requires the proposed MAIA + OVR design. Replacing SVA with a direct T2V backbone further reduces TotalScore to 62.41, with lower scores across all metrics, indicating that a degraded source trajectory undermines subsequent identity correction and reconstruction even with the same anchoring strategy. These results demonstrate that the performance gain arises from coupling reliable local identity evidence with motion-aware temporal placement, not from uniformly increasing identity constraints or substituting generic video modules.

\section{Conclusion}
\label{sec:conclusion}

We presented \textbf{MotionID}, a training-free framework for identity-preserving video generation. Instead of injecting identity as a global condition, our method first obtains a prompt-aligned source trajectory and then allocates sparse identity anchors according to motion relations. By combining budgeted anchor allocation, identity-aware candidate search, reliability-aware anchor selection, and source-aligned reconstruction, the proposed method improves identity fidelity while preserving temporal naturalness. Experiments on the OpenS2V-Eval Human-Domain benchmark show that our method achieves the best TotalScore among representative baselines, validating that explicit temporal identity allocation effectively balances identity preservation, visual quality, and motion naturalness.

\bibliographystyle{splncs04}
\bibliography{main}
\end{document}